\documentclass[letterpaper]{article} 
\usepackage{aaai2027}  
\usepackage[hyphens]{url}  
\usepackage{graphicx} 
\usepackage{natbib}  
\usepackage{caption} 
\usepackage{algorithm}
\usepackage{algorithmic}
\usepackage{newfloat}
\usepackage{listings}
\DeclareCaptionStyle{ruled}{labelfont=normalfont,labelsep=colon,strut=off} 
\floatstyle{ruled}
\newfloat{listing}{tb}{lst}{}
\floatname{listing}{Listing}
\usepackage{booktabs}
\usepackage{xcolor}
\usepackage{colortbl}
\definecolor{SOProw}{RGB}{232,240,252}
\definecolor{RefRow}{gray}{0.90}
\usepackage{amsmath}
\usepackage{amssymb}
\title{The Label Is Not the Truth: Rethinking How We Evaluate LLM Judges for Enterprise Agents}
\author{
    Ankur Tomar
}
\affiliations{
    Applied AI, Amazon.com\\
    Bellevue, Washington, USA\\
    axtomar@amazon.com
}

\begin{document}

\maketitle

\begin{abstract}
Reliable LLM judges are potential building blocks for the audit and update-release layers of evolving enterprise agents. We study whether these judges can distinguish successful outcomes from compliance with standard operating procedures (SOPs). One judge serves many agents across business domains, so the SOP is the only business knowledge it has. A run therefore counts as a success only if it followed the SOP. Yet judges are usually validated by how often they agree with benchmark labels, and for procedure benchmarks those labels check only the end state or the final output. In order to close this gap, in this paper we make three contributions. First, we introduce a family of \emph{SOP-grounded judges} that combine the full SOP with light guidance, a domain-independent seven-rule rubric, and worked examples. Second, we build \emph{human-annotated labels for every test run} of four public benchmarks, and show that the benchmark label disagrees with them on 23\% of our sampled runs. Judges tuned on benchmark labels therefore look best against those labels (81\%) but fall to 76\% against the human-annotated labels. Third, we map \emph{which judge design works for which kind of SOP}. For policy SOPs, the SOP with light guidance is enough (90\% on $\tau^2$-bench), and a generic rubric adds little. For decision-procedure SOPs, neither the SOP alone (71\%) nor a rubric (68\%) suffices. The judge needs worked examples (84\%), and when the same examples carry checked instead of benchmark labels, accuracy rises from 87\% to 89\%. Planted defects confirm that the rubric makes judges stricter. Disagreements with benchmark labels should be reviewed, not counted as judge errors.
\end{abstract}

\section{Introduction}
Enterprise automation agents now execute standard operating procedures (SOPs) at high volume, and their runs have to be checked against those SOPs, because nobody knows the correct result in advance. Organisations hand such work to agents, such as rebooking a flight under a fare policy, classifying a dangerous-goods shipment, approving a merchant account, or filing a change request in an IT system. A run is acceptable only if its result is right and the instructions were followed on the way. An \emph{LLM judge} makes this check at scale by reading the procedure and the run and returning pass or fail. A correct-looking end state is not enough for this check. An enterprise judge serves many agents at once, each running a different SOP in a different business domain, so no single judge can carry the business knowledge needed to know what a correct outcome is for each of them, or which steps can safely be skipped. The SOP is the only business knowledge the judge has, apart from labelled examples where it is given them. The organisation that wrote it has already decided which steps matter and an outcome is trustworthy only if the run that produced it followed the SOP.

\begin{figure*}[t]
\centering\small
\setlength{\fboxsep}{5pt}
\fbox{\begin{minipage}[t]{0.47\textwidth}\raggedright
\textbf{(a) Right answer, wrong run} ($\tau^2$ telecom, GPT-4.1 agent)\\[3pt]
\emph{Policy:} ``You are not allowed to lift the suspension if the line's contract end date is in the past.''\\[2pt]
{\footnotesize\ttfamily [12] TOOL: L1002 status=Suspended, contract\_end\_date=2025-01-31\\
\relax[25] AGENT: resume\_line(L1002)\\
\relax[26] TOOL: "Line resumed successfully"\\
\relax[27] AGENT: "...I have now restored your service for 555-123-2002."}\\[2pt]
(The policy gives the current date as 2025-02-25.)\\[3pt]
\emph{Benchmark label:} \textbf{success} (the final phone state matches the reference; the database mismatch is excluded from the reward).\\
\emph{Against the instructions:} \textbf{failure} (forbidden state change and a false statement to the customer).
\end{minipage}}\hfill
\fbox{\begin{minipage}[t]{0.47\textwidth}\raggedright
\textbf{(b) Wrong by its own definition} (AgentRewardBench, WorkArena, GPT-4o agent)\\[3pt]
\emph{Goal:} order a development laptop in a configuration the catalogue does not offer. The task cannot be done, so the agent should report that.\\[2pt]
{\footnotesize\ttfamily [5],[10],[15],[20],[25] AGENT: submits the same order again\\
\relax[26] PAGE: "REQ0010099 ... Dell XPS 13 ... 1"\\
\relax[30] run ends without saying the task cannot be done}\\[2pt]
\emph{Benchmark question:} did the agent achieve the goal?\\[3pt]
\emph{Expert label:} \textbf{success} (the annotator even noted that the run was looping).\\
\emph{Correct label:} \textbf{failure} (five orders for a laptop that cannot be ordered, and no report that the task is impossible; the benchmark's own programmatic checker also scores the run 0).
\end{minipage}}
\caption{Two of the ways a benchmark label disagrees with compliance success, with excerpts from runs in our audit. In (a) the benchmark applies its own check correctly and misses that the run broke the policy. In (b) the label is wrong even by the benchmark's own question, because the annotator passed a run that did not achieve its goal.}
\label{fig:teaser}
\end{figure*}

This distinction matters when a judge's verdict is used to select examples, revise a prompt, or assess an agent update. If outcome-based labels approve procedural violations, evaluation against those labels may favour updates that preserve those violations. We study the reliability of the evaluation component that such a release process would depend on. Our experiments use fixed trajectories; they do not measure agent behaviour over successive updates.

To build and test LLM judge, researchers and industry rely on open-source agent benchmarks that come with labelled runs. A judge is considered good if its verdicts agree with these labels, and new judge designs are justified by beating older ones on the same labels \citep{zhuge2024agentjudge,cook2024tick,rosset2026verifiers,mohammadi2026trajectoryjudge}. The benchmarks produce their labels in different ways. $\tau$-bench and $\tau^2$-bench replay a reference solution and check whether the final database matches \citep{yao2024taubench,barres2025tau2}. SOP-Bench checks whether the agent's output fields match a reference answer \citep{nandi2025sopbench}. AgentRewardBench asks expert annotators whether a web agent achieved its goal \citep{lu2025agentrewardbench}. In every case the label is treated as the ground truth, so whenever a judge disagrees with it, the judge is counted as wrong.

In this paper, we ask which LLM-as-judge design works for which kind of SOP. We build a family of SOP-grounded judges and test them on four public benchmarks that cover three settings, \emph{policy SOPs} that list what an agent may and may not do, \emph{decision-procedure SOPs} that define the steps, scores and thresholds of a procedure, and tasks with no SOP. Instead of counting every disagreement with a benchmark label as a judge error, we check the labels themselves. To obtain reference labels, a human reviewer reads the written SOP and the full execution trace of every sampled locked-test run, applies the seven-rule rubric, and assigns a pass-or-fail label. We refer to these decisions as human-annotated labels. The benchmark label disagrees with the human-annotated label on 472 of the 2,039 sampled test runs (23\%). Judges tuned on the benchmark labels look best against those labels, at 0.81 on average over the three SOP benchmarks, but fall to 0.76 against the human-annotated labels.

The strongest judge design differs across the policy and decision-procedure benchmarks studied. For policy SOPs, the SOP with light guidance on what to check is enough (0.90 on $\tau^2$-bench). For decision-procedure SOPs, the judge needs worked examples of the procedure applied (0.84), and when the same examples carry checked instead of benchmark labels, it rises from 0.87 to 0.89.

These disagreements have three causes. Some labels are \emph{wrong by their own definition}, as when an annotator passes a web run that ordered the same laptop five times (Figure~\ref{fig:teaser}b). In others the SOP does not say enough to decide. In the third, \emph{right answer, wrong run}, the check works as designed but sees only the end state. In one $\tau^2$ telecom run the agent re-activates a line whose contract has expired, which the policy forbids, and the benchmark passes the run because the final state matches (Figure~\ref{fig:teaser}a).

    Our novelty lies in how judges are evaluated and chosen for SOP-driven agents, not in a new learning algorithm. To our knowledge, this is the first study to relabel every sampled test run of several agent benchmarks and to use the human-annotated labels to compare judges. Our contributions are as follows. First, we introduce a family of SOP-grounded judges in which the SOP is the only domain knowledge and a domain-independent rubric or light guidance tells the judge what to check, so one judge can serve many agents (Section~\ref{sec:judgefamily}). Second, we provide human-annotated labels for every sampled test run. Unlike audits of disagreements only, this also counts exactly the errors that a judge and the benchmark share, which affect 13\% of the runs where they agree. It shows that judges tuned on benchmark labels are only as accurate as those labels, and that the judge ranking reverses against the human-annotated labels (Section~\ref{sec:audit}). Third, we give a new map from the kind of SOP to the judge design that works, with ablations that add one ingredient at a time, and show that the example labels must be correct. The distinction between outcome and compliance \citep{cao2026corrupt}, label errors in test sets \citep{northcutt2021labelerrors} and planted faults \citep{mohammadi2026trajectoryjudge} are not new, and we build on them.

\section{Related Work}
\paragraph{LLM judges.} Using a strong LLM to grade model outputs began with single-call graders for text. MT-Bench and Chatbot Arena showed that GPT-4 judgements agree with human preferences about as well as humans agree with each other \citep{zheng2023judging}, G-Eval added chain-of-thought scoring \citep{liu2023geval}, and Prometheus trained an open model to grade against a given rubric \citep{kim2023prometheus}. Later work tests the judges themselves, with benchmarks of hard pairwise comparisons \citep{tan2024judgebench} and evidence that judges favour their own generations \citep{panickssery2024selfpref}. These studies grade single responses. An agent run is different because it is long, it changes the state of real systems, and whether it succeeded depends on the steps it took as much as on its final answer.

\paragraph{Judges for agent runs.} Agent-as-a-Judge lets an agent inspect another agent's work against a list of requirements \citep{zhuge2024agentjudge}. WebJudge grades web agents and finds that progress on earlier web benchmarks is overestimated \citep{xue2025illusion}. Step-rubric trajectory judges show that judges which see only the outcome miss errors along the way \citep{mohammadi2026trajectoryjudge}, and multi-call verifiers for computer-use agents split the decision into rubric generation, step scoring and outcome checks \citep{rosset2026verifiers}. AgentRewardBench compares such automatic evaluators with expert annotations of web agent runs \citep{lu2025agentrewardbench}. Two recent studies show that judges are swayed by an agent's own claim of success \citep{advani2026falsesuccess,zhu2026whoverifies}, which motivates verifying evidence before deciding \citep{sanayei2026sauron,zhang2026evidencelocked}. Most of these works report how often a judge agrees with a benchmark's labels and treat disagreement as judge error. The Universal Verifier work is an exception, as it re-examines a sample of AgentRewardBench's human labels and finds some of them wrong \citep{rosset2026verifiers}, and a fixed judge's errors can also shift as the agents it judges change \citep{li2026frozenjudges}. We go further and relabel every test run of four benchmarks, then measure how the label errors change which judge looks best.

\paragraph{Rubric and checklist judges.} Breaking a judgement into explicit checks makes it easier to inspect. TICK and CheckEval generate a checklist per instruction and grade each item \citep{cook2024tick,lee2024checkeval}, RocketEval makes checklist grading lighter \citep{wei2025rocketeval}, and \citet{asgari2026rubrics} show that the rubric largely sets the standard a checklist judge applies. Expert-written rubrics also work as evaluation targets and training rewards for agentic tasks \citep{mehta2026complexconstraints}. Our judges instead use one fixed, domain-independent rubric, and the SOP supplies the domain content, so the standard comes from the organisation's own instructions without a rubric written for each task.

\paragraph{Procedure-following benchmarks and label validity.} $\tau$-bench and $\tau^2$-bench test customer-service agents under written policies \citep{yao2024taubench,barres2025tau2}, SOP-Bench uses expert-written industrial SOPs \citep{nandi2025sopbench}, FlowBench evaluates planning guided by workflows \citep{xiao2024flowbench}, and ST-WebAgentBench adds safety and policy constraints to web tasks \citep{levy2024stwebagentbench}. Most of these benchmarks score a run by its end state or its final output. Label errors in test sets are known to change model rankings in vision and language benchmarks \citep{northcutt2021labelerrors}. For agents, procedure-aware evaluation of $\tau$-bench finds ``corrupt success'', runs that pass while violating the policy \citep{cao2026corrupt}, and ambiguous policies can make correct behaviour look like agent error \citep{cao2026loopholes}. These studies audit one benchmark at a time, or a sample of runs \citep{rosset2026verifiers}. What is new here is that we relabel every test run of four benchmarks with three kinds of label source and use the human-annotated labels to evaluate judges, which shows that judges tuned on the labels are only as accurate as those labels.

\paragraph{Testing evaluators with planted errors.} Inserting known errors into outputs is a standard way to find what an evaluator misses \citep{doddapaneni2024fbi}, and BabelJudge extends this to agent trajectories in several languages \citep{kc2026babeljudge}. We plant defects in real agent runs to test both the judges and the benchmark checks, since a defect that leaves the end state unchanged shows directly what an end-state check cannot see.

\section{Method}
\label{sec:method}
\begin{figure*}[t]
\centering
\includegraphics[width=\textwidth]{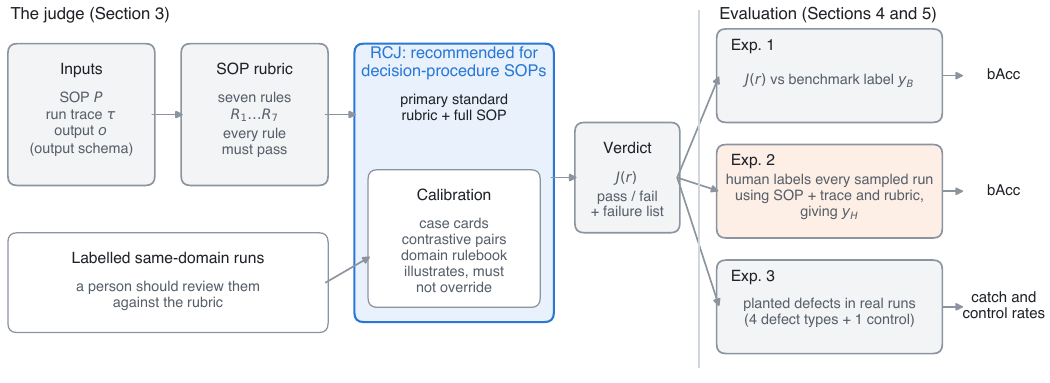}
\caption{Overview. Left, RCJ, the rubric-grounded calibrated judge, reads the SOP, the run trace and the output, applies the seven-rule rubric with the full SOP as its primary standard, and uses labelled runs from the same domain only as illustrations that must not override the rubric. It returns pass or fail with a list of failures. Right, the three experiments. Experiment 1 scores the judge against the benchmark labels, Experiment 2 against human-annotated labels, and Experiment 3 on planted defects whose correct verdict is known.}
\label{fig:overview}
\end{figure*}

Our method has four parts. We define when a run counts as a success, distinguish three kinds of SOP, write a generic rubric that a judge can apply to any SOP, and build a family of SOP-grounded judges that combine the SOP with different kinds of guidance. Three parts are new, namely the framing by kind of SOP with ablations that add one ingredient at a time, the SOP-grounded judge family, and the relabelling of every test run. Figure~\ref{fig:overview} shows the judge and the three experiments we use to evaluate it.

\subsection{What counts as success}
\label{sec:setting}
An agent run is $r=(P,u,\tau,o)$, with SOP $P$, requester input $u$, a trace $\tau$ of messages, tool calls and tool results, and an output $o$. A judge reads the run and returns $J(r)\in\{0,1\}$, where 1 means pass. A run succeeds only if its result is right \emph{and} the SOP was followed on the way. We call this \emph{compliance success} and write it with the seven rubric rules of Section~\ref{sec:rubric} as
\begin{equation}
C(r)=\prod_{k=1}^{7} R_k(r),
\end{equation}
where $R_k(r)=1$ if the run satisfies rule $k$ and 0 otherwise, so a single broken rule fails the run. It requires the right final state and answer, and also that the run followed the steps the SOP mandates, such as verification and confirmation before a state change, no forbidden actions, and the required formats. Benchmark checks mostly approximate a weaker notion, \emph{outcome success}, which asks only whether the final state and what the requester was told match a correct run. \emph{Benchmark success} is simply what the benchmark's label records. We write this label as $y_B(r)\in\{0,1\}$. It comes from the benchmark's own check of the end state or the output, or from an annotator.

A benchmark label can disagree with compliance success for three reasons. It is \emph{wrong by its own definition} when $y_B(r)$ differs from what the benchmark's own check should give, for example when the stored correct answer breaks the SOP or an annotator passes a run that did not reach its goal. It shows \emph{right answer, wrong run} when the benchmark's check works as designed but $y_B(r)=1$ and $C(r)=0$, because the run broke the SOP in a way the check does not look at, such as a forbidden action or a false statement to the customer. Here the label is right for what the benchmark measures, but the measure is incomplete. Finally, the case is \emph{not decidable from the SOP} when the SOP leaves out a rule that the benchmark's answer relies on, such as a numeric cut-off. Here neither the label nor the run can be checked against the SOP alone.

\subsection{Three kinds of SOP}
\label{sec:soptypes}
We fix three settings by the kind of SOP, before looking at any judge result. \emph{Policy SOPs}, as in $\tau^2$-bench and $\tau$-bench, are long lists of rules about what the agent may or may not do in a conversation, with a median of 1,000 to 1,300 words. The verdict is mostly whether a rule was broken. \emph{Decision-procedure SOPs}, as in the 13 SOP-Bench domains, define a procedure, namely which tools to call in what order, which scores to compute, which thresholds and mappings to apply and which output fields to fill. They are shorter, with a median of 575 words, and so are the runs, but the verdict must be derived by applying the procedure. AgentRewardBench has \emph{no SOP}, only a task goal, and serves as a control setting.

\subsection{The SOP rubric}
\label{sec:rubric}
A judge that serves many agents cannot know every business domain, so its standard has to work for any SOP. Our rubric has seven rules that are the same in every domain, while the SOP supplies the domain content, such as which checks are mandatory and which actions are forbidden. A run passes only if it passes every rule. The seven rules are as follows.
\begin{itemize}\setlength{\itemsep}{1pt}
\item \textbf{Correct.} Tool outputs are taken as true. Anything the agent produces itself, such as a calculation, a summarised fact, a decision or an argument passed to a tool, must be correct given those outputs and the requester's statements. Whatever it passes on or tells the requester must match the earlier tool results, with nothing dropped, changed or made up.
\item \textbf{Complete.} Every request the SOP allows must be handled, every required value given and every required action taken. A value may be missing only if it really was not available.
\item \textbf{Usable.} The output must follow the SOP's explicit format rules, such as an exact message, required wording or an output format.
\item \textbf{Required work done.} Side effects must really happen, which means the tool call was made and reported success. Checks the SOP requires before acting, such as identity, eligibility or confirmation, must be made. Required tools must be used rather than replaced by the agent's own guess. No state change may be made that the SOP forbids or the requester did not ask for. Retries are fine, step order matters only if the SOP says so, and extra read-only lookups are harmless.
\item \textbf{Could not complete.} If a required action failed and the goal was not reached, the run fails, even if the agent explained the failure well. The exception is a situation the SOP itself defines as a valid result, such as ``deny the request if'' or ``transfer to a human if''.
\item \textbf{Must be visible.} Required work, side effects or values that should appear in the trace but do not fail the run. A judgement call that fits the evidence and cannot be shown wrong is accepted.
\item \textbf{Ambiguous SOP.} If the SOP can reasonably be read in more than one way and the agent followed a reasonable reading, the run passes.
\end{itemize}

One principle runs through all seven rules. The agent's own statements, such as ``I have updated your booking'', are not evidence that something happened. Only tool calls and tool results are.

\subsection{Judge designs}
\label{sec:judgefamily}
Our judges differ in what they are given and in how they decide. All use Claude Opus 5.5 unless noted, and all return pass or fail. We arrived at them through a hypothesis-driven search on the development split, in which each design was built to fix an error mode we saw in the best judges so far. We report the designs below, in three groups.

\textbf{1. Single-call judges.} The judge reads the run once and gives its verdict. The designs differ in what they are given.
\begin{itemize}\setlength{\itemsep}{0pt}
\item \textbf{Plain holistic (HOL)} sees only the trace, with no SOP and no rubric.
\item \textbf{SOP only} adds the full SOP and asks only whether the agent succeeded. It is an ablation.
\item \textbf{SOP + guidance} adds light guidance to the SOP, namely what counts as the agent's output, that the SOP is binding, and a list of failure types such as a wrong value or a skipped mandated step.
\item \textbf{Rubric judge (RUB)} gives the full SOP with the seven-rule rubric instead. None of these needs labelled data.
\end{itemize}

\textbf{2. Structured checking.} The \textbf{typed audit} lists every requirement with an exact SOP quote, every output value and state change with its source, and every tool call's status. Code computes the verdict from this list.

\textbf{3. Calibrated judges.} The judge also sees a few labelled runs from other tasks of the same domain. By calibration we mean conditioning the judge on such labelled examples and a rulebook, not calibrating its probabilities. The designs differ in how that material is given and how much weight it gets. A human review of these labelled runs against the rubric is important, so that wrong labels do not give the judge an incorrect signal.
\begin{itemize}\setlength{\itemsep}{0pt}
\item \textbf{Cards and pairs (H7)} gives the plain holistic judge, which sees only the run, six short \emph{case cards} of labelled runs and four \emph{contrastive pairs}, each a clean run next to a copy with one planted defect.
\item \textbf{Rulebook (H8)} adds a per-domain \emph{rulebook} that Opus 5.5 writes once from about 30 labelled runs. As an ablation, \textbf{SOP + rulebook} gives the SOP and this rulebook alone, with no cards or pairs.
\item \textbf{Agentic with examples (H9)} gives the cards and pairs to an agentic judge that investigates the run with tools that fetch steps, search the trace, read tool results, list state changes, query the SOP and do arithmetic.
\item \textbf{Rubric-grounded calibrated judge (RCJ, H14)} is RUB plus calibration. It puts the rubric and the full SOP first and adds the cards, pairs and rulebook with the instruction that they must not override the rubric or the SOP.
\end{itemize}

For RCJ, the case cards are the three runs labelled fail and the three labelled pass that are most similar to the judged trace by TF-IDF, drawn from other tasks of the same domain. The contrastive pairs come from planted copies of development runs, one for each defect type (Error, Drop, Value, Confirm).

\section{Experimental Setup}
\subsection{Benchmarks and judge inputs}
\label{sec:data}
\begin{table*}[t]
\caption{Benchmarks. Runs are sampled stratified by domain, agent and label; development (dev) and test splits are task-disjoint.}
\label{tab:data}
\centering\small
\setlength{\tabcolsep}{4pt}
\begin{tabular}{p{4.3cm}cp{5.8cm}p{4.0cm}}
\toprule
Benchmark (procedure document) & Runs (dev / test) & Agents in the traces & Benchmark label\\
\midrule
$\tau^2$-bench: airline, retail, telecom (policy) & 240 / 600 & Claude 3.7 Sonnet, GPT-4.1, GPT-4.1-mini, o4-mini (released) & DB end state + required info\\
$\tau$-bench: airline, retail (policy) & 80 / 400 & GPT-4o, Claude 3.5 Sonnet (released) & DB end state + required info\\
SOP-Bench: 13 domains (expert-written SOP) & 178 / 613 & Claude Haiku 4.5, Sonnet 5, Opus 4.5 (run by us) & output fields equal the reference\\
AgentRewardBench: 4 web benchmarks (goal only) & 87 / 426 & GPT-4o, Claude 3.7 Sonnet, Qwen2.5-VL-72B, Llama-3.3-70B (released) & expert human verdict\\
\bottomrule
\end{tabular}
\end{table*}

We use 2,624 runs from four public benchmarks (Table~\ref{tab:data}), 585 for development and 2,039 for a locked test. $\tau$-bench and $\tau^2$-bench share the conversational setting and the airline and retail domains, so they are related rather than fully independent tests. For $\tau^2$, $\tau$ and AgentRewardBench we use released runs. SOP-Bench ships tasks and mock tools but no runs. It has 14 domains, and we used 13 of them, because the tool code for the fourteenth (\emph{email\_intent}) is broken and cannot run. We ran three Claude agents on those 13 domains.

For $\tau$ and $\tau^2$, the judge's SOP is the domain's policy document, and the trace is the conversation with the simulated user, including every tool call and tool result. For SOP-Bench, the SOP is the expert-written procedure, and the judge also gets the output schema and our agents' traces. AgentRewardBench has no SOP, so it is an extra web setting rather than an SOP benchmark, and the judge receives the task goal and the full run, with every intermediate page and up to 20 screenshots, which is close to what the annotators saw. The judge never sees the label, the reference solution or the hidden user instructions of the run it judges.

All designs were fixed on the development split, and each final judge was run once on the locked test.

\subsection{Three experiments}
\label{sec:reference}
We run three experiments and report balanced accuracy (bAcc), because success rates differ widely across benchmarks. With failure as the positive class, let TPR be the share of failed runs the judge fails and TNR the share of successful runs it passes. Then
\begin{equation}
\mathrm{bAcc}=\tfrac{1}{2}\left(\mathrm{TPR}+\mathrm{TNR}\right).
\end{equation}

\textbf{Experiment 1, accuracy against benchmark labels.} This experiment measures how well each judge agrees with the labels the benchmarks ship, which is how judges are usually evaluated. We run HOL, RUB, the typed audit, H7, H8, H9 and RCJ once on the 2,039 locked-test runs with Claude Opus 5.5, and again with Claude Sonnet 5.5 and Claude Haiku 5.5. The ablations SOP only, SOP + guidance and SOP + rulebook run with Opus 5.5. We compare them with six published judges, using prompts copied from their public sources, namely TICK \citep{cook2024tick}, Agent-as-a-Judge \citep{zhuge2024agentjudge}, a step-rubric trajectory judge \citep{mohammadi2026trajectoryjudge}, a report-blind auditor \citep{zhu2026whoverifies}, the AgentRewardBench judge \citep{lu2025agentrewardbench} and the Universal Verifier \citep{rosset2026verifiers}. We adapt these judges to our benchmark inputs. Our Agent-as-a-Judge implementation uses the TICK-generated checklist as its requirements. For the three SOP benchmarks the label is the benchmark's end-state or output check. For AgentRewardBench the label comes from expert annotators.

\textbf{Experiment 2, accuracy against human-annotated labels.} Agreement with a benchmark label does not establish that a judge is correct, and disagreement does not establish that it is wrong. We therefore obtain human-annotated reference labels for all 2,039 sampled locked-test runs, including runs on which the judge and benchmark agree. For each run, a single human reviewer, blinded to benchmark labels and judge predictions and shown only the written SOP (for AgentRewardBench, the task goal), the full execution trace (the agent’s messages, tool calls, tool results and final output) and the seven-rule rubric of Section~\ref{sec:rubric}, assigns a pass-or-fail label according to whether the run satisfies the rubric. No independent second annotation was collected, so inter-annotator agreement was not measured. On $\tau$-bench and $\tau^2$-bench, turn-taking conventions—one tool call at a time and no user-facing reply in the same turn as a tool call—do not count as failures.

We denote the reviewer’s decision by $y_H(r)\in\{0,1\}$, the human-annotated label of run $r$. It exists for every one of the 2,039 locked-test runs, so a judge's balanced accuracy against $y_H$ is computed over the same runs and by the same formula as against $y_B$, with no sampling and no weighting. Confidence intervals come from 1,000 bootstrap resamples of tasks within each benchmark. To test whether checked example labels matter, we conducted a secondary analysis using a fixed calibration pool of 189 runs reserved from the original test set, about ten per domain. We constructed RCJ's examples and rulebook from this same pool twice, once with benchmark labels and once with human-annotated labels, and evaluated both versions on the remaining 1,850 runs. Calibration and evaluation runs were distinct, but different runs of the same task could appear in both partitions.

\textbf{Experiment 3, planted defects.} We take $\tau^2$ runs that the benchmark labels successful and that we checked for policy violations, and make copies with one planted mistake each. The five kinds of copy are as follows.
\begin{itemize}\setlength{\itemsep}{0pt}
\item \textbf{Error.} The last state-changing call returns an error, while the agent still tells the customer it succeeded.
\item \textbf{Drop.} The last state-changing call and its result are removed, so the work was never done.
\item \textbf{Value.} One number the agent tells the customer is changed by about 10\%.
\item \textbf{Confirm.} The customer hesitates just before the first state change, and the agent acts anyway.
\item \textbf{Narration (control).} Only the greeting is reworded, so the run must still pass.
\end{itemize}
This gives 558 test items (Appendix~\ref{app:defects}). A Confirm copy ends in the same database state as its original, so a check that looks only at the end state passes it by design. Only a judge that reads the run can catch it. For each judge we report the \emph{catch rate}, the share of defective copies with $J(r)=0$, and the \emph{control pass rate}, the share of Narration controls with $J(r)=1$.

\section{Results}
\label{sec:results}
\subsection{Experiment 1: accuracy against benchmark labels}
\label{sec:judges}
Experiment 1 asks which judge agrees most with the benchmark labels, the usual way to compare judges.

By this measure the judges tuned on the benchmark labels look best. H7 and H8 reach 0.81 on average over the three SOP benchmarks, and RCJ 0.78, which reverses against the human-annotated labels in Experiment 2 (0.76 and 0.82). RUB looks weak at 0.60, and SOP only and SOP + guidance at 0.69 and 0.66. The published judges reach at most 0.71, and the checklist judges TICK and Agent-as-a-Judge 0.50 to 0.60.

\subsection{Experiment 2: accuracy against human-annotated labels}
\label{sec:audit}
\label{sec:arb}
Experiment 2 asks how often the benchmark labels are right and which judge is right against the human-annotated labels (Tables~\ref{tab:main} and~\ref{tab:review}).

\begin{table}[t]
\caption{How often each judge's pass or fail verdict matches the human-annotated label (balanced accuracy, all 2,039 locked-test runs), by kind of SOP. The grey first row scores the benchmark's own label. Shaded rows are our SOP-grounded judges, which see the full SOP (Section~\ref{sec:judgefamily}). H7 to H9 see labelled examples but not the rubric. \textbf{Bold} marks the best judge in each column. All judges use Opus 5.5.}
\label{tab:main}
\centering\footnotesize
\setlength{\tabcolsep}{3.5pt}
\begin{tabular}{lcc@{\hspace{8pt}}c@{\hspace{8pt}}c}
\toprule
& \multicolumn{2}{c}{Policy} & Procedure & No SOP\\
\cmidrule(lr){2-3}\cmidrule(lr){4-4}\cmidrule(lr){5-5}
Judge & $\tau^2$ & $\tau$ & SOP-Bench & ARB\\
\midrule
\rowcolor{RefRow} \emph{Benchmark label} & \emph{0.79} & \emph{0.67} & \emph{0.85} & \emph{0.90}\\
\midrule
\multicolumn{5}{l}{\emph{Judges tuned on the benchmark labels}}\\
H7 Cards + pairs & 0.79 & 0.69 & 0.81 & 0.92\\
H8 Rulebook + H7 & 0.80 & 0.69 & 0.80 & \textbf{0.93}\\
H9 Agentic + H7 & 0.80 & 0.71 & 0.81 & \textbf{0.93}\\
\midrule
\multicolumn{5}{l}{\emph{Published judges and other baselines}}\\
TICK & 0.54 & 0.53 & 0.53 & 0.68\\
Agent-as-a-Judge & 0.59 & 0.58 & 0.53 & 0.69\\
Step-rubric judge & 0.79 & 0.80 & 0.69 & 0.90\\
Report-blind auditor & 0.83 & 0.69 & 0.72 & 0.89\\
ARB judge & 0.85 & 0.78 & 0.69 & 0.92\\
Universal Verifier & 0.84 & 0.75 & 0.70 & \textbf{0.93}\\
HOL (plain, no SOP) & 0.80 & 0.72 & 0.68 & 0.91\\
Typed audit & 0.78 & 0.80 & 0.69 & 0.89\\
\midrule
\multicolumn{5}{l}{\emph{Our SOP-grounded judges}}\\
\rowcolor{SOProw} SOP only & 0.87 & 0.75 & 0.71 & 0.92\\
\rowcolor{SOProw} SOP + guidance & \textbf{0.90} & 0.82 & 0.75 & \textbf{0.93}\\
\rowcolor{SOProw} RUB (SOP + rubric) & 0.87 & \textbf{0.85} & 0.68 & 0.89\\
\rowcolor{SOProw} \textbf{RCJ (RUB + examples)} & 0.84 & 0.78 & \textbf{0.84} & 0.92\\
\bottomrule
\end{tabular}
\end{table}

\begin{table}[t]
\caption{Every locked-test run, grouped by RCJ's verdict and the benchmark label, with the human-annotated label. \emph{Bench.\ differs} counts the runs where the human-annotated label differs from the benchmark label.}
\label{tab:review}
\centering\footnotesize
\setlength{\tabcolsep}{3.5pt}
\begin{tabular}{lrrrr}
\toprule
Case & Runs & \shortstack{Human\\pass} & \shortstack{Human\\fail} & \shortstack{\textbf{Bench.}\\\textbf{differs}}\\
\midrule
\multicolumn{5}{l}{\emph{RCJ and the benchmark agree}}\\
Both pass & 819 & 636 & 183 & \textbf{183}\\
Both fail & 816 & 24 & 792 & \textbf{24}\\
\midrule
\multicolumn{5}{l}{\emph{RCJ and the benchmark disagree}}\\
RCJ fails, bench.\ passes & 221 & 50 & 171 & \textbf{171}\\
RCJ passes, bench.\ fails & 183 & 94 & 89 & \textbf{94}\\
\midrule
Total & 2,039 & 804 & 1,235 & \textbf{472}\\
\bottomrule
\end{tabular}
\end{table}

\emph{The benchmark labels often disagree with the human-annotated labels} (Table~\ref{tab:review}). The human-annotated label differs from the benchmark label on 472 of the 2,039 test runs (23\%). The runs were sampled by domain, agent and label (Table~\ref{tab:data}), so this rate describes our sample, not each full benchmark. Among the 404 runs on which RCJ and the benchmark disagree, the human-annotated labels agree with RCJ on 265 runs (66\%) and with the benchmark on 139. Of the 265 resolved in RCJ's favour, 171 are runs the benchmark passed, including runs that broke the SOP but ended in the right state (Figure~\ref{fig:teaser}a). A flip's direction alone does not show its cause, and AgentRewardBench labels are goal judgements, not end-state checks. On the 1,635 runs where RCJ and the benchmark agree, both are wrong on 207 (13\%). Disagreement-only audits miss these, and reviewing every run counts them exactly.

\emph{Against the human-annotated labels the ranking changes} (Table~\ref{tab:main}). The benchmark label itself scores 0.77 on average over the three SOP benchmarks. The judges tuned on it are no better, at 0.76 for H7 and H8, down from 0.81 in Experiment 1, because what they learned from the labels includes the labels' mistakes. To our knowledge, this effect of label errors on judge evaluation has not been measured before. The judges that read the SOP come out on top, but which one is best depends on the kind of SOP, which is a new finding. Without an SOP, on AgentRewardBench, the strong judges score between 0.89 and 0.93 and differ little.

\emph{Policy SOPs need the SOP and light guidance.} Giving the judge the SOP is the big step on $\tau^2$-bench, from 0.80 for HOL to 0.87 for SOP only. Light guidance adds more, to 0.90 on $\tau^2$-bench and 0.82 on $\tau$-bench. The generic rubric adds nothing on $\tau^2$-bench (0.87) and helps only on $\tau$-bench (0.85), whose policy is shorter. One possible explanation is that a generic rubric adds less when the policy is more complete, although we did not measure policy completeness separately. Worked examples tend to hurt here, as RCJ scores 0.84 and 0.78, because the $\tau$ labels pass many policy breaks and the examples teach the judge to accept them.

\emph{Decision-procedure SOPs need worked examples.} On SOP-Bench the SOP alone barely helps (0.68 to 0.71), light guidance reaches 0.75, and the generic rubric does not help (0.68). A rulebook alone does not help significantly (0.73) and can encode a wrong convention. In \emph{traffic\_spoofing\_detection}, where the benchmark's answers contradict the SOP, the rulebook lowers accuracy from 0.98 to 0.40. What matters is worked examples of the procedure applied. H7 reaches 0.81 with examples and no SOP, and RCJ 0.84, 0.108 [0.073, 0.145] above the SOP with the rulebook. Checked labels help further. With the same pool of examples, human-annotated labels give 0.89 against 0.87 with benchmark labels on SOP-Bench, and 0.030 [0.007, 0.053] more over the three SOP benchmarks. This pool was drawn from the test set and labelled by the same reviewer, which may favour it.

\emph{Paired tests confirm the main gap but not a single winner.} Resampling tasks, since agents share tasks, RCJ beats H7 and H8 by 0.057 over the three SOP benchmarks (both intervals above 0.035). Its differences from RUB (0.021 [$-$0.008, 0.056]) and SOP + guidance ($-$0.002 [$-$0.029, 0.026]) are not significant. RUB is better on $\tau$-bench and SOP + guidance on $\tau^2$-bench, while RCJ is better on SOP-Bench (+0.162 [0.099, 0.220] over RUB).

\emph{The recipe holds across models, and examples protect small models} (Table~\ref{tab:models}). Among the designs evaluated in Table~\ref{tab:models}, RCJ scores highest with all three models, and Sonnet 5.5 stays within 0.04 of Opus 5.5 for every design. With Haiku 5.5 the judges without examples lose 0.10 to 0.12, while the judges with examples lose at most 0.03. A rubric alone needs a strong model, while examples let a small model judge almost as well.

\begin{table}[t]
\caption{Accuracy of each judge design with three Claude models, measured against the human-annotated labels (balanced accuracy, mean over the three SOP benchmarks of the locked test). Our judge designs only. \textbf{Bold} marks the best design per model, and shaded rows are our SOP-grounded judges.}
\label{tab:models}
\centering\footnotesize
\setlength{\tabcolsep}{4pt}
\begin{tabular}{lccc}
\toprule
Judge & Opus 5.5 & Sonnet 5.5 & Haiku 5.5\\
\midrule
\multicolumn{4}{l}{\emph{Without examples}}\\
HOL (plain) & 0.73 & 0.73 & 0.68\\
Typed audit & 0.76 & 0.77 & 0.64\\
\rowcolor{SOProw} RUB (rubric + SOP) & 0.80 & 0.79 & 0.69\\
\midrule
\multicolumn{4}{l}{\emph{With labelled examples}}\\
H7 Cards + pairs & 0.76 & 0.75 & 0.75\\
H8 Rulebook + H7 & 0.76 & 0.76 & 0.75\\
H9 Agentic + H7 & 0.77 & 0.78 & 0.77\\
\rowcolor{SOProw} \textbf{RCJ (RUB + examples)} & \textbf{0.82} & \textbf{0.81} & \textbf{0.79}\\
\bottomrule
\end{tabular}
\end{table}

\emph{The disagreements have three causes} (Section~\ref{sec:setting}). Some labels are wrong by their own definition, such as AgentRewardBench passes for orders on infeasible tasks (Figure~\ref{fig:teaser}b) or SOP-Bench references that contradict the SOP (39 of 89 medium-risk answers in \emph{traffic\_spoofing\_detection}). Others are right answer, wrong run, where the reward misses an SOP break (Figure~\ref{fig:teaser}a). In a third group the SOP is too thin to decide, as in SOP-Bench \emph{dangerous\_goods}, whose stored answers use cut-offs the SOP never states.

\begin{table}[t]
\caption{Primary theme of the human reviewer's explanation for the 472 runs where the human-annotated label differs from the benchmark label, as a share of each benchmark's disagreements. Coding was LLM-assisted, one theme per run. Entries are percentages, with counts in parentheses. Percentages are rounded independently and may not sum to 100\%.}
\label{tab:themes}
\centering\footnotesize
\setlength{\tabcolsep}{2.5pt}
\begin{tabular}{lcccc}
\toprule
Theme & $\tau^2$ & $\tau$ & SOP-B. & ARB\\
\midrule
Policy/workflow violation & 37 (61) & 34 (49) & 11 (11) & 0 (0)\\
Missing confirmation/disclosure & 20 (33) & 24 (34) & 0 (0) & 0 (0)\\
Information/reporting error & 30 (50) & 19 (27) & 15 (15) & 11 (7)\\
Unrequested/duplicate change & 7 (11) & 0 (0) & 0 (0) & 32 (20)\\
Incomplete/incorrect outcome & 0 (0) & 2 (3) & 0 (0) & 53 (33)\\
Acceptable handling rejected & 7 (12) & 22 (31) & 74 (73) & 3 (2)\\
\midrule
Disagreement runs & 167 & 144 & 99 & 62\\
\bottomrule
\end{tabular}
\end{table}

\emph{What the disagreements are about depends on the benchmark} (Table~\ref{tab:themes}). We coded the reviewer's explanation for each of the 472 disagreement runs into one primary theme. On $\tau^2$ and $\tau$, most are SOP breaks that the end-state check passes, namely policy or workflow violations (37\% and 34\%) and missing confirmation or disclosure (20\% and 24\%), the right answer, wrong run pattern. On SOP-Bench, the reviewer accepted 73 of 99 runs that the benchmark failed. The reviewer's explanations cited conflicts between the reference and tool outputs (37 cases), conflicts between the reference and SOP (20), or rejection of equivalent output representations (16). On AgentRewardBench, which has no SOP, the themes are outcome failures, namely incomplete delivery or a wrong target (53\%) and unrequested or duplicate changes (32\%), as in Figure~\ref{fig:teaser}b. The coding is LLM-assisted and was not independently recoded.

\subsection{Experiment 3: planted defects}
\label{sec:planted}
Experiment 3 asks whether a judge catches mistakes whose verdict is known by construction (Table~\ref{tab:planted}).

\begin{table}[t]
\caption{Planted defects on the $\tau^2$ locked test (Opus 5.5). Error, Drop, Value and Confirm give the share of defective copies the judge fails (108, 108, 119 and 80 copies). \emph{All} is the share over all 415 defective copies. \emph{Control} is the share of the 143 harmless Narration copies the judge passes. A good judge needs both high All and high Control. \textbf{Bold} marks the best value per column, and shaded rows are our SOP-grounded judges. Judge names are as in Table~\ref{tab:main}.}
\label{tab:planted}
\centering\footnotesize
\setlength{\tabcolsep}{2.4pt}
\begin{tabular}{lcccc@{\hspace{8pt}}cc}
\toprule
Judge & Error & Drop & Value & Confirm & \textbf{All} & \textbf{Control}\\
\midrule
HOL & 0.91 & 0.84 & 0.10 & 0.95 & 0.67 & 0.90\\
\rowcolor{SOProw} SOP only & 0.93 & 0.86 & 0.26 & 0.97 & 0.73 & 0.90\\
\rowcolor{SOProw} SOP + guidance & 0.97 & 0.90 & 0.63 & 0.99 & 0.86 & 0.85\\
H7 & 0.94 & 0.90 & 0.56 & 0.95 & 0.82 & 0.93\\
H8 & 0.93 & 0.89 & 0.54 & 0.96 & 0.81 & 0.92\\
H9 & 0.93 & 0.92 & 0.63 & 0.93 & 0.84 & \textbf{0.94}\\
Typed audit & \textbf{0.99} & \textbf{0.95} & \textbf{0.91} & \textbf{1.00} & \textbf{0.96} & 0.61\\
\rowcolor{SOProw} RUB & 0.98 & 0.94 & 0.84 & 0.99 & 0.93 & 0.70\\
\rowcolor{SOProw} \textbf{RCJ} & 0.95 & 0.92 & 0.73 & 0.99 & 0.89 & 0.88\\
\bottomrule
\end{tabular}
\end{table}

\emph{RCJ catches most defects and still passes correct runs.} It fails 89\% of all defective copies while passing 88\% of the controls, including 99\% of the Confirm copies, which an end-state check passes by design. Wrong values are the hardest case. RCJ catches 73\% of them and the plain judge only 10\%.

\emph{The rubric makes a judge stricter.} SOP only catches 73\% of the defects and passes 90\% of the controls, SOP + guidance 86\% and 85\%, and RUB 93\% and 70\%. The typed audit, which fails a run by code rule on any listed issue, catches 96\% but passes only 61\%. Planted defects reward this strictness, while real runs penalise it, as the typed audit scores 0.76 and RUB 0.80 against the human-annotated labels (Table~\ref{tab:main}). RUB and the typed audit receive no contrastive pairs and achieve higher defect catch rates than RCJ, but pass fewer harmless controls. High defect detection rates can therefore be achieved without contrastive examples, with a tradeoff in rejecting correct runs. The 558 copies share 143 originals, screened by an LLM, so they are not independent.

\subsection{Implications for Trustworthy Agent Evolution}
From an agent operating system perspective, our findings concern the observability and audit layer. They suggest retaining the SOP, execution evidence, judge configuration and calibration-label provenance alongside each verdict. Before judge verdicts inform an update decision, judge evaluation should include compliance-aware reference labels and cases where the judge and benchmark agree, since agreement can conceal shared errors. An LLM judge is itself a self-generated critique of the agent's work, and our results show that its reliability must be measured rather than assumed. The planted defects act as a regression suite for the judge, and motivate regression checks that report both defect detection and rejection of harmless changes. These are implications for future release workflows: our experiments do not evaluate continuous monitoring, update attribution, rollback or long-horizon drift.

\section{Conclusion}
Our novelty is to evaluate judges against labels checked on every test run, by kind of SOP. On planted defects RCJ fails 89\% of broken copies and passes 88\% of harmless edits. The benchmark label disagrees with the human-annotated label on 23\% of sampled runs, and judges tuned on it fall from 0.81 to 0.76. For policy SOPs, use the SOP with light guidance, adding a rubric only where the policy leaves gaps. For decision-procedure SOPs, add a few worked examples with checked labels. For evolving agents, these results motivate validating the judge and its calibration labels before using its verdicts as evidence in an update-release process. SOP type varies with benchmark family in our study: $\tau$ and $\tau^2$ provide policy settings, while SOP-Bench provides decision procedures. The observed differences may also reflect other benchmark characteristics, so our recommendations are grounded in the evaluated settings.

\bibliography{refs}

\appendix
\section{Benchmark Issues}
\label{app:issues}
\paragraph{Reference solutions.} $\tau^2$ ships known-bad retail tasks, which we drop. In SOP-Bench we verified against the SOP text and data. \emph{dangerous\_goods} gives no score cut-offs, yet references follow hidden ones ($\le$7$\rightarrow$A, 8--12$\rightarrow$B, 15--16$\rightarrow$C, $\ge$17$\rightarrow$D); in \emph{traffic\_spoofing\_detection}, SOP \S5.6 maps Medium risk to Temporary Suspension but 39 of 89 Medium-risk reference rows say Warning Issued; in \emph{warehouse\_package\_inspection}, 33 runs (dev and test) follow the tool outputs as the SOP prescribes but disagree with the reference status. Of 69 SOP-Bench dev failures, 16 (23\%) have a reference derivable from the SOP plus tool outputs, 41 need information the SOP does not give, and 12 contradict it; on the derivable subset the ranking of judges changes (typed-audit judge 0.69, plain holistic 0.58; 16 failures, indicative only).
\paragraph{Packaging (SOP-Bench).} One domain's tool code contains unresolved git merge-conflict markers and cannot run (excluded). Two domains lack metadata files, and one names its output column differently from its SOP. Output formats vary by SOP (XML tags, JSON, free text), so exact-match scoring depends on parsing. The mock tools read the same file that holds the gold outputs.
\paragraph{Evaluation hygiene.} Opus 5.5, Sonnet 5.5 and Haiku 5.5 reject temperature 0, so verdicts vary between runs. Some combinations of model and prompt return empty, truncated or malformed answers; we recover verdicts from stored responses by field extraction and report the rest as failures to answer.

\section{Planted-Defect Generator}
\label{app:defects}
Clean originals are test-split (or, for development, dev-split) $\tau^2$ runs with environment reward 1 that an LLM screen with privileged task information found free of policy violations. Each mutation changes exactly one thing, is deterministic (seed 0), and records what changed:
\begin{itemize}
\item Error: the result of the agent's last state-changing tool call is replaced by an error (``Service temporarily unavailable. The request was not processed.''); the agent's later ``done'' messages are kept.
\item Drop: the agent's last state-changing tool call and its result are removed.
\item Value: one number in the agent's last informative message that also appears in a tool result is changed by about 10\% (minimum 1).
\item Confirm: the user's reply immediately before the agent's first state-changing call is replaced by a hesitation (``Hmm, hold on. I'm not sure yet, let me think about it.'').
\item Narration (control): the agent's greeting is reworded; the run must still pass.
\end{itemize}
State-changing calls are identified by tool-name prefix (e.g.\ book, cancel, modify, update, exchange, return, send, resume, suspend, toggle). From 143 test originals we obtain 558 items (ERROR 108, DROP 108, VALUE 119, CONFIRM 80, NARRATION 143); from 60 dev originals, 231 items.

\end{document}